\documentclass[conference]{IEEEtran}
\usepackage[T1]{fontenc}
\usepackage[utf8]{inputenc}
\usepackage{times}

\usepackage[numbers]{natbib}
\usepackage{multicol}
\usepackage[bookmarks=true]{hyperref}

\usepackage{amsmath,amssymb,amsthm,mathtools}
\usepackage{graphicx}
\usepackage{booktabs}
\usepackage{multirow}
\usepackage{xcolor}
\usepackage{colortbl}
\usepackage{microtype}

\hypersetup{
  colorlinks=true,
  linkcolor=blue!60!black,
  citecolor=teal!60!black,
  urlcolor=blue!60!black,
  pdftitle={The Illusion of Success: Why Valid Demonstrations Break Visuomotor Policies},
  pdfauthor={Hanyun Cui, Lingwei Cao, Kangye Ji, Yuan Meng, Zhi Wang},
  pdfsubject={Preprint},
}

\newcommand{\SE}{\mathrm{SE}(3)}
\newcommand{\weff}{w_{\mathrm{eff}}}

\AtBeginDocument{%
  \setlength{\abovedisplayskip}{4pt plus 1pt minus 1pt}%
  \setlength{\belowdisplayskip}{4pt plus 1pt minus 1pt}%
  \setlength{\abovedisplayshortskip}{2pt plus 1pt minus 1pt}%
  \setlength{\belowdisplayshortskip}{2pt plus 1pt minus 1pt}%
}

\begin{document}

\title{The Illusion of Success: Why Valid Demonstrations Break Visuomotor Policies}

\author{%
  Hanyun Cui$^{1}$, Lingwei Cao$^{2}$, Kangye Ji$^{1}$, Yuan Meng$^{1}$, Zhi Wang$^{1,\dagger}$\\[2pt]
  {\normalsize $^{1}$Tsinghua University \quad $^{2}$South China University of Technology}%
}

\maketitle

\begin{abstract}

Task success is the standard filter for keeping robot demonstrations.
Yet successful demonstrations can still make strong visuomotor policies freeze in place or fail under new camera views. 
Our key insight is that task success verifies only open-loop action completion and leaves closed-loop visual observations unchecked.
In this paper, we move beyond outcome-only filtering to formalize closed-loop reliability, revealing why outcome-valid demonstrations still break visuomotor policies and establishing principled criteria to prevent these failures.
In time, a pause reaching one action-chunk execution window pairs a still image with zero motion. Executing zero motion leaves the image unchanged, locking the robot in a \emph{Freezing Trap}.
In space, generalizing to large camera shifts requires both true 3D perspective and object visibility. While 2D edits lack 3D parallax, naive 3D re-rendering preserves physical success yet clips key objects out of frame, leaving the policy visually blind.
We introduce an annotation-free framework combining pause trimming, visibility-guarded viewpoint re-rendering, and test-time sampling with no new data.
During offline curation, pause trimming keeps pauses below the execution window, and viewpoint re-rendering rejects 3D views clipping key objects. At deployment, test-time sampling draws multiple action chunks from frozen weights to escape residual freezing without retraining.
Experiments across LIBERO, LIBERO-Plus, RoboCasa365, and a physical Franka FR3 arm show that our framework eliminates the Freezing Trap across $\pi_{0.5}$, GR00T~N1.7, and OpenWAM, surpasses native baselines under severe camera shifts, and delivers consistent gains on real-human teleoperation and physical manipulation.
Code will be released soon.
\end{abstract}

\IEEEpeerreviewmaketitle

\section{Introduction}
\label{sec:intro}

\begin{figure}[t]
  \centering
  \includegraphics[width=\columnwidth]{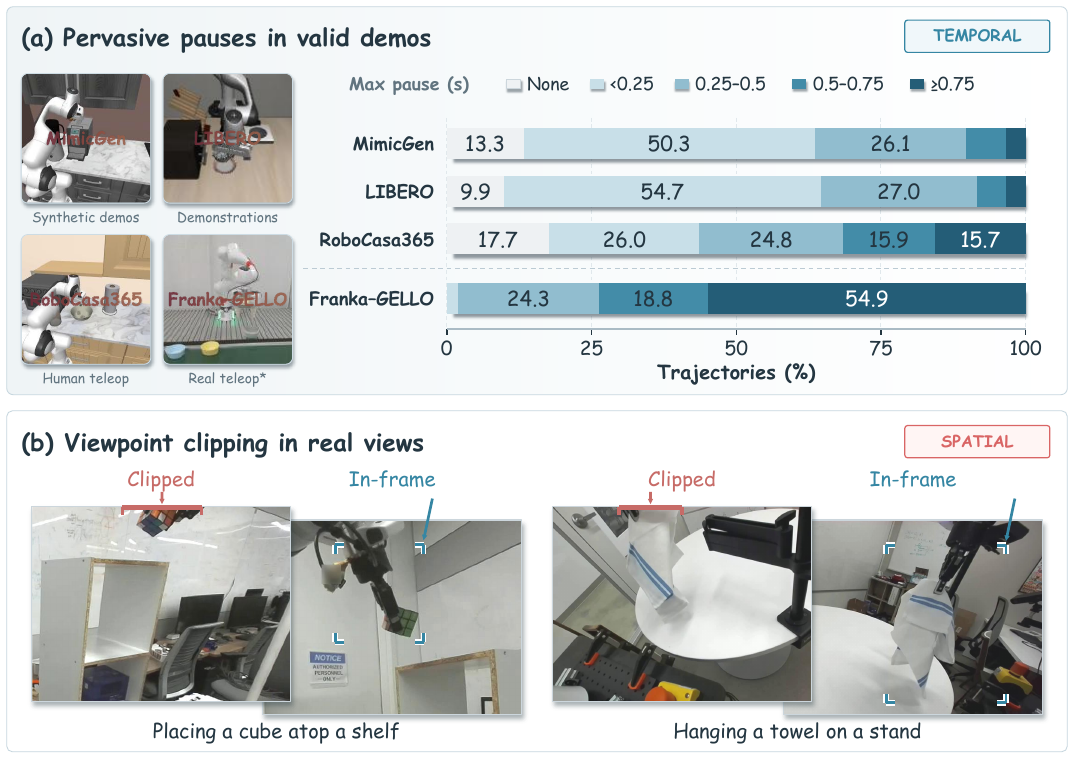}
  \vspace{-4pt}
  \caption{\textbf{Hidden observation failures in valid demonstrations.}
  \textbf{(a) Temporal pauses.} Valid demonstrations across MimicGen, LIBERO, RoboCasa365, and Franka-GELLO routinely contain long pauses, with $54.9\%$ of real teleoperation trajectories stalling for at least $0.75\text{ s}$. Detection uses end-effector speed in simulation and timestamped joint motion on Franka-GELLO$^*$.
  \textbf{(b) Viewpoint clipping.} Dual-camera pairs from two successful DROID demonstrations~\protect\citep{Khazatsky-RSS-24} show the same manipulation state clipped in one view yet visible in the other.}
  \label{fig:motivation}
  \vspace{-6pt}
\end{figure}

Across synthetic data generators~\citep{mandlekar2023mimicgen,lin2025cpgen}, replayed rollouts, and real-world human teleoperation, the default criterion for keeping a robot demonstration is whether it succeeds at the task.
Yet task success creates an illusion of data quality.
As illustrated in Fig.~\ref{fig:motivation}, outcome-valid demonstrations frequently harbor temporal pauses and viewpoint clipping that make strong visuomotor policies~\citep{intelligence2025pi05} freeze in place or fail under new camera views. 
Our key insight is that task success verifies only open-loop action completion and leaves visual observations unchecked for closed-loop action-chunking policies~\citep{zhao2023act,chi2023diffusionpolicy}.
To close this gap, we shift demonstration curation from outcome verification to closed-loop reliability.

In time, valid demonstrations routinely contain pauses across both simulation benchmarks and real teleoperation (Fig.~\ref{fig:motivation}a), yet their closed-loop impact is widely misunderstood.
Prior practice strips idle frames heuristically~\citep{kim2024openvla}, discards slow episodes~\citep{mandlekar2021robomimic,belkhale2023dataquality}, or expects chunking to smooth hesitation~\citep{zhao2023act}.
On $100\%$ MuJoCo~\citep{todorov2012mujoco} replay-verified mixtures matched in duration and average speed, smooth slow-downs merely slow  $\pi_{0.5}$~\citep{intelligence2025pi05} into gradual timeouts, whereas intermittent pauses freeze the same model in place and drive success near zero.
Freezing occurs whenever a single continuous pause reaches one action-chunk execution window, independent of total idle time.
Once a pause reaches that window, a still image becomes paired with zero motion. Executing zero motion leaves the image unchanged, locking the robot in a \emph{Freezing Trap} that episode reweighting cannot break.
Even when nearly half of each stalled trajectory is stationary, success holds under brief pauses and plunges only past this window.
Larger model capacity amplifies this trap.
On the same stalled data where $3.64\text{B}$ $\pi_{0.5}$ freezes, a $3.69\text{M}$ flow policy~\citep{tong2024otcfm} stays freeze-free, illustrating an Expressivity Paradox in which tighter fitting sharpens the zero-motion peak at static frames and amplifies the Freezing Trap.

In space, the same observation gap arises when camera placement clips the manipulation region out of frame even in successful real-world demonstrations (Fig.~\ref{fig:motivation}b), a failure that recurs under viewpoint augmentation~\citep{fei2025liberoplus}.
Re-rendering successful trajectories from new 3D views preserves physics without re-simulation, yet fixed tabletop orbits clip elevated targets out of frame and leave the policy visually blind.
Conversely, strong 2D augmentation~\citep{teoh2024greenaug} keeps targets in frame, yet image-plane edits cannot reproduce the perspective and occlusion changes caused by large camera shifts~\citep{chen2024roviaug,qureshi2025splatsim,yu2025real2render2real}.

\begin{figure*}[!t]
  \centering
  \includegraphics[width=0.96\textwidth]{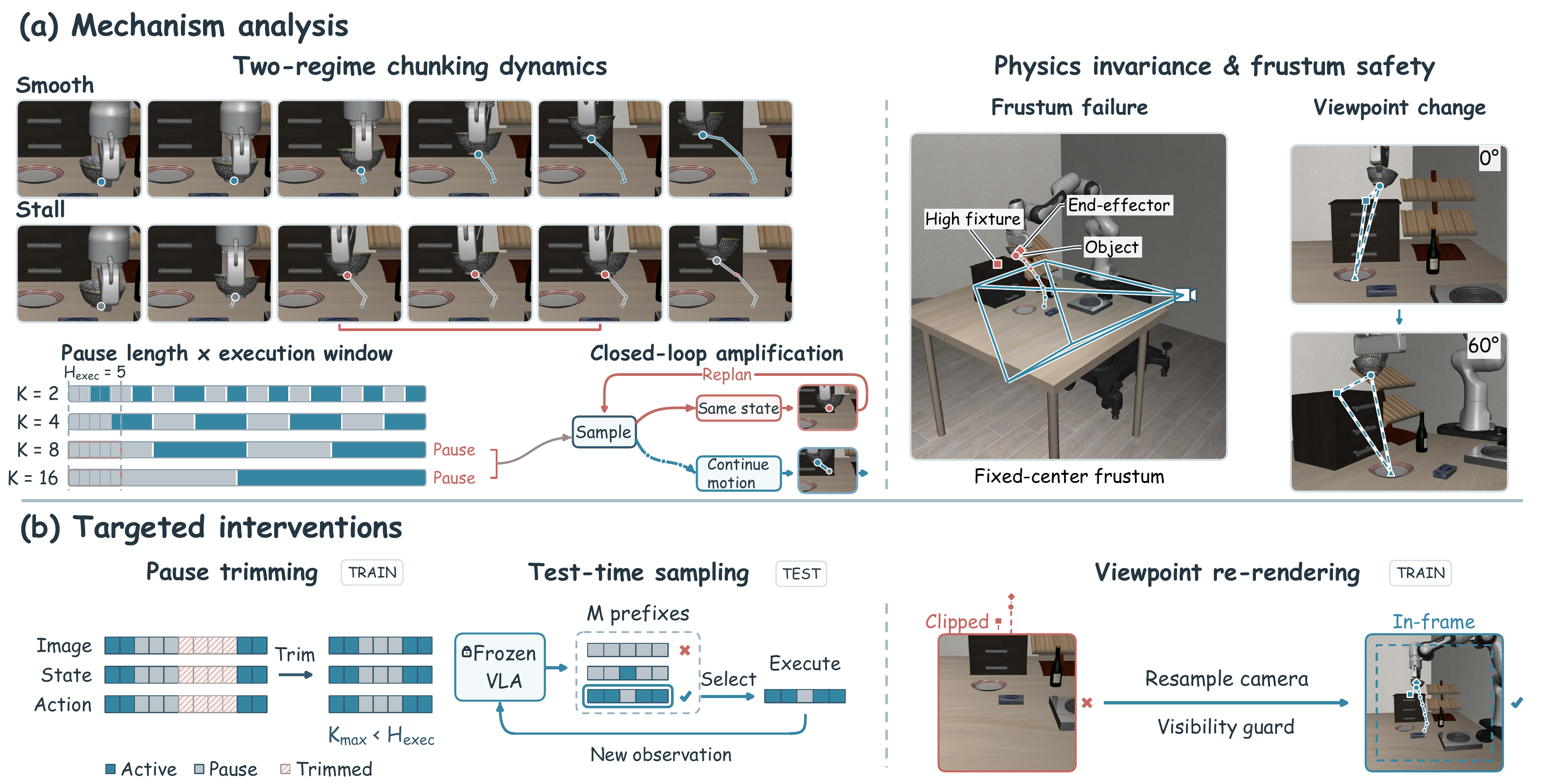}
  \vspace{-4pt}
  \caption{\textbf{The Freezing Trap, viewpoint clipping, and targeted interventions.}
  \textbf{(a) Failure mechanisms.} In time, a pause reaching the execution window $K \ge H_{\mathrm{exec}}$ pairs a still image with zero motion. Executing zero motion leaves the image unchanged, locking the policy in the Freezing Trap. In space, fixed-center 3D orbits preserve physics from $0^\circ$ to $60^\circ$ yet clip elevated objects out of frame.
  \textbf{(b) Targeted interventions.} Offline pause trimming removes excess static frames across images, states, and actions to enforce $K_{\max} < H_{\mathrm{exec}}$. At deployment, test-time sampling draws $M$ action prefixes from the frozen model and selects an active chunk without retraining. Viewpoint re-rendering resamples 3D cameras under a visibility guard to keep key objects in frame.}
  \label{fig:method}
  \vspace{-4pt}
\end{figure*}

In this paper, we introduce an annotation-free framework combining pause trimming, visibility-guarded viewpoint re-rendering, and test-time sampling from offline curation to deployment, as shown in Fig.~\ref{fig:method}.
During offline curation, pause trimming synchronously removes excess static frames across images, states, and actions to cap pauses below the execution window while preserving contact buffers. Viewpoint re-rendering then synthesizes physics-invariant 3D views from stored simulator states, rejecting clipped orbits and composing with 2D augmentation.
At deployment, test-time sampling shares one visual encoding and batches multiple noise draws through the frozen action head to diagnose residual freezing and select active chunks without retraining.
Across $\pi_{0.5}$, GR00T~N1.7~\citep{nvidia2026gr00tn17}, and OpenWAM~\citep{wang2026openwam},
our full framework restores stalled policies on LIBERO-Goal from $4.4\%$ to $70.4\%$ on $\pi_{0.5}$ and from $62.6\%$ to $92.6\%$ on GR00T~N1.7, while pause trimming alone restores OpenWAM from $1.0\%$ to $88.6\%$. Our framework also surpasses native baselines under $45^\circ\text{--}60^\circ$ shifts, lifts RoboCasa365~\citep{nasiriany2026robocasa365} teleoperation from $22.8\%$ to $26.9\%$, and raises Franka FR3 GELLO success from $17.5\%$ to $40.0\%$.

Our contributions are threefold.
\vspace{-2pt}
\begin{enumerate}\setlength{\itemsep}{0.5pt}\setlength{\parskip}{0pt}
  \item \textbf{Failure mechanisms.} We distinguish smooth slow-down from the Freezing Trap, identify the Expressivity Paradox, and formalize frustum visibility for 3D re-rendering.
  \item \textbf{Annotation-free framework.} We unify pause trimming, visibility-guarded viewpoint re-rendering, and test-time sampling from offline curation to deployment.
  \item \textbf{Cross-paradigm validation.} Over $100{,}000$ rollouts across VLAs, OpenWAM, real-human RoboCasa365, and a Franka FR3 arm~\citep{liu2023libero,fei2025liberoplus,nasiriany2026robocasa365}, we beat slow-episode filtering, map a $45^\circ$ crossover, and show full composition beats every stage.
\end{enumerate}

\section{Related Work}
\label{sec:related}

\noindent\textbf{Outcome-Filtered Data and Curation.}
Automated generators scale data via replay~\citep{mandlekar2023mimicgen,lin2025cpgen} yet filter solely by task success, ignoring closed-loop visual ambiguity. Offline quality analyses~\citep{mandlekar2021robomimic,belkhale2023dataquality} confound pauses with path heterogeneity, while rollout-based curation~\citep{chen2025demoscore,agia2025cupid} incurs costly online rollouts and discards hesitant episodes instead of repairing pauses offline.

\vspace{1pt}
\noindent\textbf{Action Chunking and Stalling.}
Chunking policies using VAEs~\citep{zhao2023act}, diffusion~\citep{chi2023diffusionpolicy}, or flow matching~\citep{intelligence2025pi05} skip brief pauses, yet prior work does not explain how pauses reaching an execution window create the Freezing Trap in high-capacity models. Prior VLA heuristics such as initial no-op trimming or re-querying~\citep{kim2024openvla} overlook mid-trajectory pauses, copycat analyses assume history conditioning rather than Markovian stalling~\citep{wen2020copycat}, and test-time sampling prioritizes temporal consistency over escaping zero modes~\citep{liu2025bid}.

\vspace{1pt}
\noindent\textbf{Viewpoint Augmentation.}
Viewpoint sensitivity~\citep{fei2025liberoplus} motivates 2D compositing~\citep{teoh2024greenaug} without 3D parallax and generative editing~\citep{chen2024roviaug} that risks contact distortion. Conversely, 3D re-rendering preserves geometry~\citep{qureshi2025splatsim,yu2025real2render2real}, yet reconstruction adds asset overhead, fixed orbits clip elevated keypoints, and prior work rarely establishes when 3D overtakes strong 2D augmentation.
\section{Mechanism Analysis}
\label{sec:theory}

Task success verifies only open-loop action completion while leaving the closed-loop mapping $o_t \mapsto \mathbf{a}_{t:t+H}$ unchecked, as shown in Fig.~\ref{fig:method}a, inducing the Freezing Trap in time and viewpoint clipping in space.

\subsection{\texorpdfstring{Smooth Slow-Down and the Freezing Trap}{Smooth Slow-Down and the Freezing Trap}}

Consider a Markovian policy $\pi_\theta(\mathbf{a}_{t:t+H} \mid o_t, s_t)$ predicting $H$-step chunks and executing $H_{\mathrm{exec}} \le H$ steps per replan over $T_{\max}$, with speed $v_t = \|\mathbf{a}_t^{\mathrm{xyz}}\|_2$, stalled steps $v_t < \epsilon$, and freeze rate $z$.

\noindent\textbf{Smooth slow-down.} Uniform slow-down lowers speed without creating a zero-motion mode. Under frame-uniform sampling, mixing a fraction $\alpha$ of $\gamma$-fold slower trajectories with $\gamma > 1$ into native data gives slowed episodes $\gamma$ times more frames, raising their gradient weight to
\begin{equation}
  \weff(\alpha, \gamma) = \frac{\alpha \gamma}{(1 - \alpha) + \alpha \gamma} > \alpha.
  \label{eq:weff}
\end{equation}
Because slowed episodes still command nonzero motion at every state, average speed scales by roughly $1 / [(1 - \alpha) + \alpha \gamma]$, causing gradual timeouts near $T_{\max}$ while keeping $z$ near zero.

\noindent\textbf{The Freezing Trap.} Intermittent pauses pair static frames with zero-motion chunks. Suppose contiguous $K$-frame pauses at static pose $s^*$ occupy a fraction $\rho \in (0, 1)$ of training frames. Only the last $H_{\mathrm{exec}} - 1$ pause frames reach active motion, whereas the first $\max(0, K - H_{\mathrm{exec}} + 1)$ carry all-zero prefixes $\mathbf{a}_{t:t+H_{\mathrm{exec}}}$ spanning a full replan cycle, yielding global stall-prefix fraction
\begin{equation}
  p_{\mathrm{trap}}(K, H_{\mathrm{exec}}; \rho) = \rho \cdot \max\!\left(0,\; 1 - \frac{H_{\mathrm{exec}} - 1}{K}\right).
  \label{eq:ptrap}
\end{equation}
Because all $K$ paused frames share nearly identical observation $o(s^*)$, combining them with $c_{\mathrm{nat}}$ moving frames through $s^*$ yields local stall-prefix probability
\begin{equation}
  q_{\mathrm{local}}(K, H_{\mathrm{exec}}) = \frac{\max(0,\, K - H_{\mathrm{exec}} + 1)}{K + c_{\mathrm{nat}}}.
  \label{eq:qlocal}
\end{equation}
At deployment, sampling a zero-motion prefix at $o(s^*)$ leaves robot and image fixed, so replanning resamples zero motion with probability $q_{\mathrm{local}}$ and expected escape time $H_{\mathrm{exec}} / (1 - q_{\mathrm{local}})$ diverges as $q_{\mathrm{local}} \to 1$, exhausting $T_{\max}$.

\noindent\textbf{Testable predictions.} Eqs.~(\ref{eq:weff})--(\ref{eq:qlocal}) yield three predictions verified in Sec.~\ref{sec:experiments}. Episode reweighting restores slowed-episode weight to $\alpha$, yet all $K$ paused frames still condition on $o(s^*)$, keeping $q_{\mathrm{local}}$ high for $K \gg H_{\mathrm{exec}}$. At fixed $\rho$, stall prefixes appear at $K \ge H_{\mathrm{exec}}$, and collapse strikes once $K \gg H_{\mathrm{exec}}$ overwhelms $c_{\mathrm{nat}}$ past $T_{\max}$. Under flow matching, lower-capacity policies smooth over the zero-velocity mode at $o(s^*)$ and escape, whereas tightly fit high-capacity models resolve it sharply and enter the Freezing Trap, modulated by $H_{\mathrm{exec}}$ and visual conditioning.

\subsection{Viewpoint Clipping and Frustum Safety}

In space, modifying only camera extrinsics, field of view, lighting, and materials preserves physics without re-simulation, yet fixed tabletop orbits clip elevated targets such as cabinet tops. Let $\mathcal{P}_{\mathrm{traj}} \subset \mathbb{R}^3$ collect keypoints of the end effector, active objects, and elevated fixtures so every admissible $\SE$ view satisfies, for all $\mathbf{p} \in \mathcal{P}_{\mathrm{traj}}$,
\begin{equation}
  z_c(\mathbf{p}) > z_{\min}, \qquad (u(\mathbf{p}), v(\mathbf{p})) \in [m, 1 - m]^2,
  \label{eq:frustum}
\end{equation}
with camera depth $z_c(\mathbf{p})$, normalized coordinates $(u(\mathbf{p}), v(\mathbf{p}))$, and border margin $m \in [0.06, 0.08]$. Conversely, 2D edits keep targets in frame under mild shifts yet cannot reproduce 3D parallax or disocclusion under large $\SE$ rotations, predicting a crossover above which visibility-guarded viewpoint re-rendering overtakes 2D augmentation.

\section{Method}
\label{sec:method}

Guided by Sec.~\ref{sec:theory}, we combine pause trimming, visibility-guarded viewpoint re-rendering, and test-time sampling with no new data, as shown in Fig.~\ref{fig:method}b.

\subsection{Pause Trimming}
\label{sec:method_dyngate}

To eliminate the Freezing Trap in Eqs.~(\ref{eq:ptrap})--(\ref{eq:qlocal}) while keeping hesitant episodes, pause trimming caps every continuous pause at $K_{\max} < H_{\mathrm{exec}} \le H$. Stalled steps satisfy $v_t < \epsilon$ for relative actions, or $\|\mathbf{q}_{t+1} - \mathbf{q}_t\|_2 f_s < \epsilon_q$ with stationary gripper $|\Delta g_t| f_s < \epsilon_g$ at $f_s\text{ Hz}$ joint teleoperation. For every maximal stalled run $[t_s, t_e]$ exceeding $K_{\max}$, we synchronously remove $[t_s + K_{\max}, t_e]$ across images, states, and actions, retaining $K_{\max}$ buffer frames spanning $0.10\text{--}0.15\text{ s}$, as shown in Fig.~\ref{fig:method}b. Because removed frames lie inside static holds without gripper transitions, endpoints, kinematic continuity, and action labels remain valid while forcing $p_{\mathrm{trap}} \equiv q_{\mathrm{local}} \equiv 0$.

\begin{table*}[!t]
\centering
\caption{Temporal dynamics and frozen-weight sampling on $\pi_{0.5}$ and OpenWAM, reporting success, speed $v$, freeze rate $z$, $M{=}8$ zero-mode mass $p_0$ (Std50 in (b)), bimodal rate (Bim.), and Std500 McNemar $p$ vs.\ Native~$^{\dagger}$, Smooth~$2.0\times^{\ddagger}$, and Stall~$2.0\times^{*}$.}
\label{tab:exp1}
\footnotesize
\renewcommand{\arraystretch}{0.90}
\setlength{\tabcolsep}{2.0pt}
\begin{minipage}[t]{0.492\textwidth}
\centering
\textbf{(a) $\pi_{0.5}$ ($3.64\text{B}$ VLA) Policy Dynamics}\\[1pt]
\begin{tabular*}{\linewidth}{@{\extracolsep{\fill}}lccccc@{}}
\toprule
Training Setting & Std500 & LP2591 & $v$ & $z$ & McNemar $p$ \\
\midrule
Native ($1.0\times$) & 55.8\% & 29.5\% & .581 & 0.2\% & --- \\
Smooth $1.5\times$ & 48.8\% & 25.6\% & .440 & 0.2\% & $1.6\text{e-}3^{\dagger}$ \\
Smooth $2.0\times$ & 46.2\% & 21.7\% & .331 & 0.3\% & $6.1\text{e-}5^{\dagger}$ \\
Smooth $3.0\times$ & 26.4\% & 9.1\% & .251 & 0.5\% & $7.7\text{e-}32^{\dagger}$ \\
\rowcolor{red!6}
Stall $2.0\times$ (Frame) & \textbf{4.4\%} & \textbf{2.5\%} & .118 & \textbf{74.1\%} & $1.3\text{e-}61^{\ddagger}$ \\
Stall Ep-Rewt & 18.8\% & 9.0\% & .188 & 56.5\% & $1.2\text{e-}17^{*}$ \\
\rowcolor{teal!8}
\textbf{Pause Trim (Ours)} & \textbf{57.8\%} & \textbf{30.5\%} & \textbf{.569} & \textbf{0.9\%} & $1.9\text{e-}77^{*}$ \\
\bottomrule
\end{tabular*}
\end{minipage}
\hfill
\begin{minipage}[t]{0.492\textwidth}
\centering
\textbf{(b) OpenWAM ($6.0\text{B}$ WAM) Policy Dynamics}\\[1pt]
\begin{tabular*}{\linewidth}{@{\extracolsep{\fill}}lccccc@{}}
\toprule
OpenWAM Setting & Std500 & LP140 & $z$ & $p_0$ & McNemar $p$ \\
\midrule
Native ($H{=}16$) & 94.6\% & 75.7\% & 0.1\% & 0.0\% & --- \\
Smooth $2.0\times$ & 61.2\% & 45.0\% & 0.5\% & 0.6\% & $2.4\text{e-}39^{\dagger}$ \\
\rowcolor{red!6}
Stall $2.0\times$ (Frame) & \textbf{1.0\%} & \textbf{0.0\%} & \textbf{68.7\%} & \textbf{75.2\%} & $4.9\text{e-}91^{\ddagger}$ \\
Stall Ep-Rewt & 1.0\% & 5.7\% & 53.9\% & 64.2\% & $1.00^{*}$ \\
Stall Pause-Mask & 8.4\% & 5.7\% & 60.8\% & 70.1\% & $1.5\text{e-}10^{*}$ \\
Stall $2.0\times$ ($H{=}32$) & 41.2\% & 29.3\% & 38.8\% & 27.7\% & $6.2\text{e-}61^{*}$ \\
\rowcolor{teal!8}
\textbf{Pause Trim (Ours)} & \textbf{88.6\%} & \textbf{71.4\%} & \textbf{0.1\%} & \textbf{0.0\%} & $2.8\text{e-}132^{*}$ \\
\bottomrule
\end{tabular*}
\end{minipage}

\vspace{2pt}

\begin{minipage}[t]{0.492\textwidth}
\centering
\textbf{(c) Frozen-Weight Sampling on $\pi_{0.5}$ (Std500)}\\[1pt]
\begin{tabular*}{\linewidth}{@{\extracolsep{\fill}}lccccc@{}}
\toprule
Probe / Rule ($M$) & Std500 & $v$ & $z$ & $p_0$ & Bim. \\
\midrule
\rowcolor{red!6}
Stall $2.0\times$ ($8$) & 4.8\% & .118 & 74.2\% & 73.7\% & 57.4\% \\
Stall Ep-Rewt ($8$) & 18.0\% & .189 & 56.6\% & 58.5\% & 70.3\% \\
Rejection ($8$) & 29.0\% & .340 & 23.8\% & 66.7\% & 60.9\% \\
Rejection ($16$) & \textbf{32.4\%} & .427 & \textbf{11.8\%} & 63.5\% & 78.2\% \\
\rowcolor{teal!8}
Best-of-$M$ ($8$) & \textbf{31.0\%} & .413 & 21.7\% & 66.0\% & 60.7\% \\
\bottomrule
\end{tabular*}
\end{minipage}
\hfill
\begin{minipage}[t]{0.492\textwidth}
\centering
\textbf{(d) Frozen Sampling \& Horizon Control on OpenWAM (Std50)}\\[1pt]
\begin{tabular*}{\linewidth}{@{\extracolsep{\fill}}lccccc@{}}
\toprule
Probe / Rule ($M$) & Std50 & $v$ & $z$ & $p_0$ & Bim. \\
\midrule
\rowcolor{red!6}
Stall $2.0\times$ ($8$) & 2.0\% & .080 & 70.5\% & 75.2\% & 38.9\% \\
Rejection ($8$) & 8.0\% & .140 & 33.6\% & 75.2\% & 27.9\% \\
\rowcolor{teal!8}
Best-of-$M$ ($8$) & \textbf{14.0\%} & .152 & \textbf{33.0\%} & 76.3\% & 25.1\% \\
Stall $H{=}32$ ($8$) & 46.0\% & .251 & 39.3\% & 27.7\% & 65.0\% \\
\rowcolor{teal!8}
\textbf{Pause Trim ($8$)} & \textbf{96.0\%} & \textbf{.657} & \textbf{0.2\%} & \textbf{0.0\%} & \textbf{0.0\%} \\
\bottomrule
\end{tabular*}
\end{minipage}
\vspace{-3pt}
\end{table*}

\subsection{Viewpoint Re-Rendering}
\label{sec:method_frustum}

In simulation, we reload stored MuJoCo joint states and re-render new camera views without re-running physics, as shown in Fig.~\ref{fig:method}b. Centering orbits on the bounding box of $\mathcal{P}_{\mathrm{traj}}$, we rejection-sample extrinsics and field of view until Eq.~(\ref{eq:frustum}) keeps all trajectory keypoints in frame, falling back to the native view if the sampling budget expires. We randomize lighting and textures only on background surfaces, keep interacted objects, grippers, and the wrist camera clean, and certify rigid-body physics invariance with an XML structural hash. Applying pause trimming beforehand composes both offline stages, and adding 2D color and crop augmentation yields 3D Re-Render+2D. Because Eq.~(\ref{eq:frustum}) is purely geometric, it also guards real-robot mounts and 3D renderers~\citep{qureshi2025splatsim,yu2025real2render2real} via forward-kinematics keypoints at shifts $\ge 45^\circ$, while wrist-safe 2D suffices up to $30^\circ$.

\subsection{Test-Time Sampling}
\label{sec:method_escape}

To diagnose the Freezing Trap and recover active motion without retraining, test-time sampling shares one visual encoding per replanning step and batches $M$ Gaussian noise draws through the frozen action ODE head, as shown in Fig.~\ref{fig:method}b, yielding candidate chunks $\{\hat{\mathbf{a}}^{(i)}\}_{i=1}^M$ with speed and zero-mode mass
\begin{equation}
\begin{aligned}
  v^{(i)} &= \frac{1}{H_{\mathrm{exec}}} \sum_{k=1}^{H_{\mathrm{exec}}} \bigl\|(\hat{\mathbf{a}}_k^{(i)})^{\mathrm{xyz}}\bigr\|_2, \\
  p_0 &= \frac{1}{M} \sum_{i=1}^{M} \mathbb{I}\bigl[v^{(i)} < \epsilon_{\mathrm{zero}}\bigr].
\end{aligned}
\label{eq:flowprobe}
\end{equation}
With $\epsilon_{\mathrm{zero}} \ll \epsilon_{\mathrm{act}}$, a step is bimodal when the batch contains both stalled chunks below $\epsilon_{\mathrm{zero}}$ and active chunks at or above $\epsilon_{\mathrm{act}}$. Without external verifiers, \emph{Rejection Sampling} keeps the default draw when $v^{(1)} \ge \epsilon_{\mathrm{zero}}$ and otherwise selects $\arg\max_i v^{(i)}$, whereas \emph{Best-of-$M$ Sampling} always executes $\arg\max_i v^{(i)}$. This deployment step rescues latent skill in bimodal states while exposing the all-zero regime at $q_{\mathrm{local}} \to 1$, which requires offline pause trimming.

\section{Experiments}
\label{sec:experiments}

Across over $100{,}000$ MuJoCo~\citep{todorov2012mujoco} rollouts and physical Franka FR3 trials, we evaluate the Freezing Trap across model paradigms, the $45^\circ$ viewpoint crossover, end-to-end composition, and real-world transfer.

\vspace{2pt}\noindent\textbf{Experimental setup.}
We evaluate LIBERO-Goal~\citep{liu2023libero} on $500$-episode Std500 and $50$-episode Std50 splits, $7$-axis LIBERO-Plus~\citep{fei2025liberoplus} on $2{,}591$-episode LP2591 plus OpenWAM subsets LP140 and LP280, $8$-task real-human RoboCasa365~\citep{nasiriany2026robocasa365} on L1 and L5, and a GELLO-teleoperated $7$-DoF Franka FR3 arm. Spanning visual trainability, generative paradigm, and scale, we test unfrozen-vision $3.64\text{B}$ VLA $\pi_{0.5}$~\citep{intelligence2025pi05} at $H{=}10$ and $H_{\mathrm{exec}}{=}5$, frozen-VLM $3.14\text{B}$ VLA GR00T~N1.7~\citep{nvidia2026gr00tn17} at $H{=}16$ and $H_{\mathrm{exec}}{=}8$, $6.0\text{B}$-trainable OpenWAM~\citep{wang2026openwam} at $H{=}16$ and $H_{\mathrm{exec}}{=}8$, and $3.69\text{M}$ CoordConv OT-CFM~\citep{tong2024otcfm} at $H{=}16$. LIBERO-Goal settings train on $250$ native episodes or $500$ episodes in $1{:}1$ mixtures using $2{,}000$ rank-$16$ LoRA steps on $\pi_{0.5}$, $6{,}000$ action-head steps on GR00T~N1.7, and $1{,}500$ steps on OpenWAM. Using normalized translational OSC L2 norm for $v_t$, we set $K_{\max}{=}3$, $\epsilon{=}0.03$ on LIBERO and $0.02$ on RoboCasa365, $\epsilon_{\mathrm{zero}}{=}0.04$, $\epsilon_{\mathrm{act}}{=}0.15$, $\pm 22^\circ \times \pm 10^\circ$ orbits at $m{=}0.08$, and wide $\pm 55^\circ$ orbits at $m{=}0.06$. Synthetic slow-downs re-track native paths via MuJoCo OSC with uniform stretching or zero-velocity holds, and paired tests report exact two-sided McNemar $p$-values.

\subsection{Temporal Reliability}
\label{sec:exp_temporal}

\noindent\textbf{Intermittent pauses collapse policies that tolerate smooth slow-downs.} In Table~\ref{tab:exp1}a,c, smooth slow-downs keep $z \le 0.5\%$, whereas matched pauses drop Std500 success from $46.2\%$ to $4.4\%$ and raise $p_0$ to $73.7\%$, near the $87.3\%$ bound of Eq.~(\ref{eq:qlocal}) at $K{=}31.5, c_{\mathrm{nat}}{=}0$. Episode reweighting (Ep-Rewt) fails to break the Freezing Trap, achieving only $18.8\%$ on Std500 with a $56.5\%$ freeze rate. On an independent draw-$1$ noise stream in Table~\ref{tab:exp1}c, frozen Best-of-$M$ Sampling lifts passive Stall $2.0\times$ Std500 from $4.8\%$ to $31.0\%$, whereas pause trimming restores native performance at $57.8\%$. A $K_{\max}{=}3$ buffer matches $K_{\max}{=}0$ on Std500 at $57.8\%$ versus $58.4\%$ while raising $\epsilon{=}0.10$ replayability from $88.2\%$ to $92.8\%$.

\begin{table*}[!t]
\centering
\caption{End-to-end composition on stalled LIBERO-Goal across $\pi_{0.5}$ and GR00T~N1.7, reporting Std500, macro $7$-axis LP2591, dual-camera (external + wrist, $30$/angle) shifts over $0\text{--}30^\circ$ ($n{=}90$) and $45\text{--}60^\circ$ ($n{=}60$), and Std500 freeze rate $z$.}
\label{tab:exp3}
\footnotesize
\renewcommand{\arraystretch}{0.90}
\setlength{\tabcolsep}{2.2pt}
\begin{minipage}[t]{0.488\textwidth}
\centering
\textbf{(a) $\pi_{0.5}$}\\[1pt]
\begin{tabular*}{\linewidth}{@{\extracolsep{\fill}}lccccc@{}}
\toprule
Method & Std500 & LP2591 & $0\text{--}30^\circ$ & $45\text{--}60^\circ$ & $z$ \\
\midrule
Ref: Native & 55.8\% & 29.5\% & 46.7\% & 38.3\% & 0.2\% \\
\rowcolor{red!6}
Raw Stall $2.0\times$ & 4.4\% & 2.5\% & 2.2\% & 0.0\% & 74.1\% \\
\quad+\,3D Re-Render+2D & 58.4\% & 35.7\% & 51.1\% & 45.0\% & 9.8\% \\
\quad+\,Pause Trim & 57.8\% & 30.5\% & 48.9\% & 43.3\% & 0.9\% \\
\rowcolor{teal!8}
\textbf{Full (Trim$\to$3D+2D)} & \textbf{70.4\%} & \textbf{49.5\%} & \textbf{63.3\%} & \textbf{66.7\%} & \textbf{0.9\%} \\
\bottomrule
\end{tabular*}
\end{minipage}
\hfill
\begin{minipage}[t]{0.488\textwidth}
\centering
\textbf{(b) GR00T~N1.7}\\[1pt]
\begin{tabular*}{\linewidth}{@{\extracolsep{\fill}}lccccc@{}}
\toprule
Method & Std500 & LP2591 & $0\text{--}30^\circ$ & $45\text{--}60^\circ$ & $z$ \\
\midrule
Ref: Native & 92.8\% & 73.6\% & 80.0\% & 65.0\% & 0.1\% \\
\rowcolor{red!6}
Raw Stall $2.0\times$ & 62.6\% & 43.3\% & 48.9\% & 30.0\% & 5.5\% \\
\quad+\,3D Re-Render+2D & 88.2\% & 72.3\% & 85.6\% & 58.3\% & 0.2\% \\
\quad+\,Pause Trim & 80.0\% & 59.4\% & 75.6\% & 46.7\% & 0.2\% \\
\rowcolor{teal!8}
\textbf{Full (Trim$\to$3D+2D)} & \textbf{92.6\%} & \textbf{76.9\%} & \textbf{94.4\%} & \textbf{85.0\%} & \textbf{0.1\%} \\
\bottomrule
\end{tabular*}
\end{minipage}
\vspace{-3pt}
\end{table*}

\begin{figure*}[!t]
  \centering
  \includegraphics[width=1.00\textwidth]{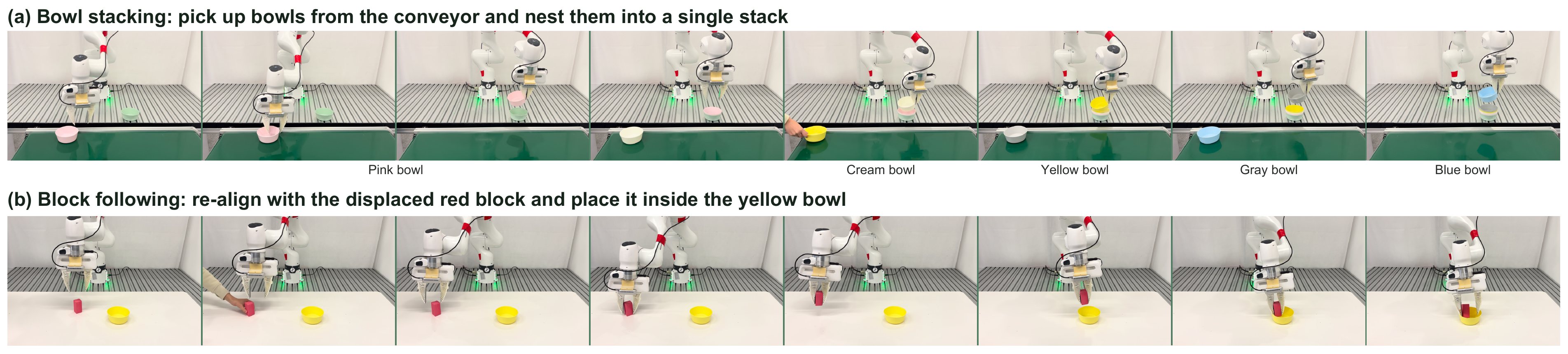}
  \vspace{-4pt}
  \caption{\textbf{Real-world Franka FR3 evaluation tasks.}
  \textbf{(a)} In \emph{Bowl Stacking}, the arm picks up incoming bowls from a moving conveyor and nests them into a single stack.
  \textbf{(b)} In \emph{Block Following}, the arm re-aligns with a manually displaced red block and places it inside the yellow bowl.}
  \label{fig:real_world}
  \vspace{-3pt}
\end{figure*}

\begin{table}[!t]
\centering
\caption{Franka FR3 GR00T~N1.7 evaluation ($20$ trials/task), lifting pooled success from $7/40$ to $16/40$ (two-sided Fisher $p{=}0.047$).}
\label{tab:real_world}
\footnotesize
\renewcommand{\arraystretch}{0.92}
\setlength{\tabcolsep}{3.0pt}
\begin{tabular*}{\linewidth}{@{\extracolsep{\fill}}lccc@{}}
\toprule
Training Data & Bowl Stacking & Block Following & Avg. \\
\midrule
Raw GELLO & 0/20 (0\%) & 7/20 (35\%) & 17.5\% \\
\rowcolor{teal!8}
\textbf{Ours (Pause Trim)} & \textbf{4/20 (20\%)} & \textbf{12/20 (60\%)} & \textbf{40.0\%} \\
\bottomrule
\end{tabular*}
\vspace{-3pt}
\end{table}

\vspace{2.5pt}\noindent\textbf{The Freezing Trap transfers across paradigms regardless of baseline accuracy.} On OpenWAM in Table~\ref{tab:exp1}b,d, Smooth $2.0\times$ avoids freezing, whereas Stall $2.0\times$, episode reweighting, and continuous-video loss masking all collapse despite high Native accuracy. Frozen Best-of-$M$ Sampling lifts Std50 from $2.0\%$ to $14.0\%$, whereas pause trimming restores $88.6\%$ on Std500 and $71.4\%$ on LP140. On GR00T~N1.7, Smooth $2.0\times$ stays freeze-free at $76.4\%$ Std500, whereas Stall $2.0\times$ drops to $62.6\%$ with $17.6\%$ bimodal steps. Its frozen VLM and wider window reduce canonical freezing via Eqs.~(\ref{eq:ptrap})--(\ref{eq:qlocal}), yet large camera shifts still expose this zero mode in Sec.~\ref{sec:exp_h5}.

\vspace{2.5pt}\noindent\textbf{Contiguous pause length relative to $H_{\mathrm{exec}}$ drives collapse.} At fixed paused-episode idle fraction $\rho \approx 47\%$, or $31\%$ of mixture frames, $\pi_{0.5}$ holds $36.6\text{--}40.8\%$ Std500 up to $K{=}16.1$ with low $p_0$ below $H_{\mathrm{exec}}$. Past $H_{\mathrm{exec}}$, $p_0$ tracks Eq.~(\ref{eq:ptrap}) through $80.3\%$ peak bimodal steps, where Rejection Sampling reduces $K{=}16$ freezing from $35.0\%$ to $5.9\%$ and lifts Std500 to $44.4\%$, before full collapse occurs at $K{=}31.5$. In Table~\ref{tab:exp1}b, doubling OpenWAM to $H{=}32$ and $H_{\mathrm{exec}}{=}16$ on the same data drops $p_0$ to $27.7\%$ and raises Std500 from $1.0\%$ to $41.2\%$ and LP140 from $0.0\%$ to $29.3\%$, confirming horizon causality.

\vspace{2.5pt}\noindent\textbf{Higher capacity and tighter fitting amplify freezing.} Across all $42$ $(K, H_{\mathrm{exec}})$ cells, $3.69\text{M}$ OT-CFM stays at $z \le 1.8\%$. Within $\pi_{0.5}$, frozen-vision rank-$2$ LoRA cuts Std50 $z$ from $75.6\%$ to $39.6\%$, while training from $250$ to $2{,}000$ steps drives $30$-trial $z$ from $10.5\%$ to $77.0\%$, peaking at $80.5\%$ as loss tightens.

\vspace{2.5pt}\noindent\textbf{Trimming hesitant demonstrations beats discarding them on human teleoperation.} Hesitant episodes retain valuable contact recoveries. Across $7{,}356$ RoboCasa365 demonstrations, $18.5\%$ exceed the pause threshold, reaching $89.6\%$ on individual tasks. Over $1{,}920$ pooled L1 and L5 $\pi_{0.5}$ rollouts, untrimmed hesitant demonstrations outperform random subsets at $22.5\%$ versus $17.2\%$, and pause trimming reaches $26.9\%$, surpassing untrimmed data, fast-episode filtering at $22.8\%$, and random curation with $p \le 0.047$, as well as 2D-augmented filtering at $24.1\%$. Gains concentrate on five contact-rich tasks, while three long-horizon tasks remain near zero.

\subsection{Viewpoint Generalization}
\label{sec:exp_h4}

\noindent\textbf{Visibility-guarded viewpoint re-rendering sustains accuracy past $45^\circ$.} On LIBERO-Goal, it keeps keypoints visible in $99.2\%$ of narrow and $100.0\%$ of wide views versus $21.2\%$ and $33.4\%$ for fixed-center orbits with verified XML invariance. On $\pi_{0.5}$ LP2591, 3D Re-Render+2D lifts success from $29.5\%$ under Native to $51.9\%$. In dual-camera $\SE$ sweeps over $500$ rollouts per setting, both 3D variants outperform Strong 2D at every angle, with pure 3D Re-Render staying nearly flat from $70.0\%$ at $0^\circ$ to $67.0\%$ across $45^\circ\text{--}60^\circ$ while Strong 2D drops from $61.0\%$ to $48.5\%$ with $p \le 8.5\text{e-}4$. Masking the wrist view isolates the $45^\circ$ crossover, where Strong 2D matches 3D Re-Render+2D at $26.3\%$ versus $25.0\%$ over $0^\circ\text{--}30^\circ$ before dropping to $13.5\%$ versus $22.0\%$ at $45^\circ\text{--}60^\circ$ with $p{=}0.0060$. On OpenWAM LP280, viewpoint re-rendering raises success from $68.6\%$ under Strong 2D to $78.9\%$ and camera-shift accuracy from $62.5\%$ to $85.0\%$.

\subsection{End-to-End Composition}
\label{sec:exp_h5}

\noindent\textbf{Full composition outperforms every single stage across $\pi_{0.5}$ and GR00T~N1.7.} In Table~\ref{tab:exp3}, applying 3D Re-Render+2D alone diversifies canonical static frames, cutting Std500 freezing from $74.1\%$ to $9.8\%$ on $\pi_{0.5}$ and lifting GR00T~N1.7 to $88.2\%$. Yet it exports the Freezing Trap to perturbed views, leaving $23.9\%$ LP2591 freezing ($37.3\%$ Std50 bimodal steps) on $\pi_{0.5}$ and $58.3\%$ success over $45^\circ\text{--}60^\circ$ on GR00T~N1.7. Full composition trims pauses first, eliminates the Freezing Trap across canonical and shifted views, matches or surpasses Native on Std500, and outperforms every stage and Native on LP2591 and $45^\circ\text{--}60^\circ$ with $p \le 0.011$.

\vspace{2.5pt}\noindent\textbf{Test-time sampling rescues shifted views without degrading clean policies.} At deployment over $45^\circ\text{--}60^\circ$, $M{=}8$ Best-of-$M$ Sampling lifts frozen GR00T Raw Stall from $30.0\%$ to $63.3\%$ and 3D Re-Render+2D from $58.3\%$ to $78.3\%$, both with $p \le 0.0075$. On full-framework models over Std50, Rejection Sampling guards without degradation at $p{=}1.00$, holding $70.0\%$ versus $72.0\%$ on $\pi_{0.5}$ and $86.0\%$ versus $86.0\%$ on GR00T~N1.7.

\subsection{Real-World Experiments}
\label{sec:exp_real}

\noindent\textbf{Pause trimming more than doubles real-robot success without new data.} On physical Franka FR3 manipulation in Fig.~\ref{fig:real_world} and Table~\ref{tab:real_world}, pause trimming alone raises pooled success across \emph{Bowl Stacking} and \emph{Block Following} from $17.5\%$ to $40.0\%$, confirming that capping continuous pauses below $H_{\mathrm{exec}}$ improves physical execution. Here, we isolate pause trimming on hardware and leave full physical composition to future work.

\section{Conclusion and Future Work}
\label{sec:discussion}

Open-loop task success leaves visual observations unchecked, causing valid demonstrations to trigger the Freezing Trap and viewpoint clipping, which our annotation-free framework eliminates.
Building on these findings, we will complete full hardware composition under real camera shifts across broader tasks and robots.
Testing broader architectures, history conditioning, and event-conditioned gating will clarify how memory and deliberate waiting affect the Freezing Trap.
We will release pause trimming, viewpoint re-rendering, and test-time sampling as an open-source toolkit.

\bibliographystyle{plainnat}
\bibliography{references}

\end{document}